\documentclass[letterpaper, 10 pt, conference]{ieeeconf}  

\IEEEoverridecommandlockouts                              

\usepackage{multicol}

\usepackage{amsmath,amssymb,amsfonts}
\usepackage{graphicx}
\usepackage{textcomp}

\usepackage{graphicx}
\usepackage{subfigure}
\usepackage{epsfig} 
\usepackage{dirtytalk}
\usepackage[normalem]{ulem}

\usepackage{doi}

\usepackage{algorithm}
\usepackage{algpseudocode}
\usepackage[thinc]{esdiff}
\usepackage{derivative}
\usepackage{xcolor}
\usepackage{comment}
\usepackage{array}

\let\proof\relax

\usepackage{amsthm}

\usepackage{xpatch}

\xpatchcmd{\proof}{\itshape}{\bfseries}{}{}

\theoremstyle{plain}
\newtheorem{theorem}{Theorem}
\newtheorem{lemma}{Lemma}

\newtheorem{defn}{Definition}

\newtheorem{assumption}{Assumption}

\let\labelindent\relax
\usepackage{stfloats,microtype,balance,enumitem}

\usepackage[some, bottom]{background}

\usepackage{multicol}
\usepackage{hyperref}
\usepackage[capitalize,noabbrev]{cleveref}

\usepackage{bbm}

\title{Trust-Aware Safe Manipulator Control in Robot-To-Human Handovers$^*$\thanks{*This work received support from the Naval Research Laboratory.}}

\author{
Ariana Spalter$^{1,2}$,
Maria Charitidou$^{3}$, John S. Baras$^{1}$, and Laura M. Hiatt$^{2}$
\thanks{$^{1}$The authors are with the Department of Electrical and Computer Engineering and the Institute for Systems Research, The University of Maryland,
        College Park, MD, USA. Emails:
        \{aspalter, baras\}@umd.edu}
\thanks{$^{2}$The authors are with the Navy Center for Applied Research in AI, U.S. Naval Research Laboratory,
        Washington, D.C., USA. Emails:
        \{ariana.y.spalter.civ, laura.m.hiatt.civ\}@us.navy.mil}
\thanks{$^{3}$The author is with the Institute of Mechanical Engineering, Ecole Polytechnique Fédérale de Lausanne (EPFL), CH-1015 Lausanne, Switzerland. Email: maria.charitidou@epfl.ch}
}

\newcommand{\systemfullname}[1][]{TRIK (Trajectory Refinement with iKinQP) }

\newcommand{\systemshorthand}[1][]{TRIK}

\begin{document}


\maketitle
\thispagestyle{empty}
\pagestyle{empty}

\begin{abstract}

Safety and trust are both vital components of successful robot-to-human (R2H) handover tasks. 
While safety is studied heavily, trust is often thought of as either a result of safety or performance, or is not considered at all. 
In this work, we develop a novel, dynamic computational model of human trust during R2H handovers that is inspired by prior human robot interaction (HRI) studies. It incorporates concepts of robot performance, a person's general propensity to trust, and a person's perceived danger due to the object held by the robot. 
We then embed this model into a novel controller for trust-aware, safe R2H handovers, 
which uses computed trust to inform how conservative the robot's motion should be in real-time. 
We formally prove that the resulting kinematic trajectories maintain safety, 
and show conditions for our design to scale to the full robot manipulator dynamics.
We experimentally validated our work both on a simulated and real R2H handover task. Our simulation study analyzed the impact of performance weight on computed trust, allowing us to ground the weight to prioritize smoothness and proper rewards for performance and safety during a R2H task. In our real-world experiments, we validated our theoretical contributions and showed, through comparison to prior work, how adding a trust model to a safety controller can increase the conservatism and computed trust with minimal loss in task completion time.

\end{abstract}



\section{Introduction}
\label{sec:introduction}


As robots become increasingly integrated into human environments, it becomes vital to understand not just how safe the robot is behaving, but also if a human will be willing to delegate work to and share space with it; i.e., whether humans {\em trust} the robot \cite{wang2023human}. This is especially important for robot to human (R2H) handovers, where people and robots work in close proximity. 

For a robot to adjust its behavior in real-time due to changes in trust, its control strategy must include a real-time update of the person's trust value. To do so, a computational trust model \cite{wang2023human} can be used to produce a computed trust value as a proxy for actual trust.
During a R2H handover task, this computed trust value can be used by the robot in different ways.
One approach increased a person's trust in a robot by designing the robot to exhibit non-verbal cues, through gaze \cite{grigore2013joint}. However, this requires the person to always attend / look at the robot, which is not always realistic \cite{ortenzi2021object}. Other approaches consider how the robot's motion can influence computed trust \cite{walker2015robot, rahman2025biomimetic}. For example, one approach adjusted both the robot's desired handover location and angle of approach to maximize the computed trust \cite{rahman2025biomimetic}. These approaches, however, do not provide safety guarantees for the resulting robot motion, which is not ideal for humans and robots working in close proximity.

To this end, we make two contributions to the area of trust-aware, safe R2H handovers. First, we formalize a new computational model of trust that dynamically updates computed trust over the course of a handover task, based on three established trust components that are of particular relevance to close proximity, R2H handovers \cite{wang2023human}: robot performance; 
a person's {\em a priori}, general propensity to trust \cite{colquitt2007trust, dragostinov2022preliminary}; and a person's perceived danger during the handover \cite{saad2025development,leusmann2023database, oechsner2025influence}. Second, we develop a novel, trust-aware robot controller that provides safety guarantees. As the baseline controller, we use \systemfullname[]\cite{spalterECC}, which enforces safety according to international safety standards for collaborative robots, ISO/TS 15066 \cite{ISO15066}. If the computed trust is high, the Trust-Aware TRIK controller adheres to ISO/TS 15066 distance and velocity limits; as computed trust lowers, it adheres to more conservative limits (i.e., the robot maintains a farther distance from the person). 

We formally prove that the resulting trajectories maintain safety under this scaling. In doing so, we also prove the trajectories are valid for both the full robotic manipulator dynamics model and the kinematics-based manipulator model. We then demonstrate our method with a manipulator completing a R2H handover task in the human robot gym \cite{hrgym} simulator and on real Kinova3 robots. Through our simulation study, we investigated the impact of the choice of performance weight on computed trust for a given user during a successful, timed out, and unsafe execution of the R2H task. This study helped us ground the performance weight in the computed trust model to balance reducing oscillations in the computed trust with properly rewarding events effecting task performance and safety during the R2H task. 

From this, we validated the full Trust-Aware TRIK controller, and therefore our theoretical result, on a real-world collaborative assembly task with a R2H handover. We were able to show how including the computed trust in our prior ISO/TS safe TRIK controller increases the safety conservatism and computed trust peaks during the task with minimal loss in completion time in comparison to an ISO/TS Speed and Separation Monitoring (SSM) baseline and TRIK controller.

\section{Preliminaries}

This section provides the necessary mathematical background for our work, including Control Barrier Functions \eqref{CBFHeader} and the robot manipulator system \eqref{RobotSysHeader}. Within \eqref{RobotSysHeader}, a prior safe robot controller we build off \eqref{TRIKHeader} is also introduced.

\subsection{Control Barrier Functions} \label{CBFHeader}

Consider the following control-affine, nonlinear system: 

\begin{equation} \label{SysEq}
    \dot{x} = f(x) + g(x) u
\end{equation}
where $x \in \mathcal{X}\subseteq \mathbb{R}^n,$ $u\in \mathcal{U}\subseteq \mathbb{R}^m$ is the state and input of the system, respectively, and $f:\mathcal{X}\rightarrow \mathbb{R}^n$ and $g:\mathcal{X}\rightarrow \mathbb{R}^{n\times m}$ are known Lipschitz continuous functions. Given initial condition $x(0)=x_0\in \mathcal{X}$, we assume that \eqref{SysEq} has a unique solution that exists for all $t \geq 0$.
The system \eqref{SysEq} is subject to a safety constraint $x(t) \in \mathcal{S},$ for every $t\geq 0,$ where $\mathcal{S}\subseteq \mathbb{R}^n$ is the safe set defined as $\mathcal{S} = \{ \hspace{0.05cm} x \in \mathbb{R}^n: h(x) \geq 0 \}$ and $h: \mathcal{X} \rightarrow \mathbb{R}$  is a continuously differentiable function. 

\begin{defn}(\cite{ames2016control})\label{SafeSetDef} System \eqref{SysEq} is safe w.r.t. the safe set $\mathcal{S},$ if $\mathcal{S}$ is forward invariant, i.e., $x_0 \in \mathcal{S}$$ \implies$$ x(t) \in \mathcal{S}, \; \forall t \geq 0$.
\end{defn}

\begin{defn}(\cite{ames2019control}) \label{CBFDEF}
    The continuously differentiable function $h: \mathcal{X} \rightarrow \mathbb{R}$ is a control barrier function (CBF) for \eqref{SysEq} if an extended class $\mathcal{K}$ function $\alpha$\footnote{An extended class  $\mathcal{K}$ function $\alpha:\mathbb{R}\rightarrow \mathbb{R}_{\geq 0}$ is a locally Lipschitz continuous, strictly increasing function with $\alpha(0)=0.$}
    exists such that $\forall x \in \mathcal{S}$:
    \begin{equation} \label{CBF}
    \begin{aligned}
        \sup_{u \in \mathcal{U}} \dot{h}(x,u) \geq -\alpha(h(x)), 
    \end{aligned}
    \end{equation}
where $\dot{h}(x,u):=\frac{\partial h}{\partial x}(f(x)+g(x)u).$ 
\end{defn}

\begin{theorem}(\cite{ames2016control})\label{CBFInvariance} If $h$ is a CBF for \eqref{SysEq}, then any locally Lipschitz continuous controller $u$$=$$k(x)$ satisfying $\dot{h}(x,k(x))$$ \geq$$-\alpha( h(x)),$ $\forall$$x$$\in $$\mathcal{S}$ renders \eqref{SysEq} safe w.r.t. set
$\mathcal{S}$.
\end{theorem}

Using quadratic programming (QP), a control law can be designed to ensure forward invariance of $\mathcal{S}$ while minimally deviating from a nominal control input $u_{d}(x,t) \in \mathcal{U}$ \cite{ames2016control}:
\begin{equation} \label{CBF-QP}
\begin{gathered}
    u^*(x) = \text{argmin}_{u \in \mathcal{U}} \Vert u-u_{d}(x,t)\Vert_2^2 \\
    \hspace{3.15cm} \text{s.t.} \hspace{0.15cm} \dot{h}(x,u) \geq -\alpha (h(x)) 
\end{gathered}
\end{equation}
\subsection{Robot Manipulator System} \label{RobotSysHeader}

We consider a robot manipulator with fully observable dynamics \cite{kelly2005control}: 
\begin{equation} \label{Dynamics}
D(q)\ddot{q}+C(q,\dot{q})\dot{q}+G(q)=\tau,
\end{equation}
where $q,\dot{q}, \ddot{q} \in \mathbb{R}^n$ represent the joint position, joint velocity, and joint acceleration respectively, $D(q) \in \mathbb{R}^{n\times n}$ is the inertia matrix, $C(q,\dot{q}) \in \mathbb{R}^{n\times n}$ is the vector of centrifugal and Coriolis forces, $G(q) \in \mathbb{R}^n$ are the gravitational forces, and $\tau\in \mathbb{R}^n$ represents the torques applied at the joints. 

For the robot system \eqref{Dynamics}, we aim to derive a control law to track and refine trajectories using a PD controller:
\begin{equation} \label{PD_Control}
    \tau(t) = K_p e(t) + K_v \dot{e}(t),
\end{equation}
where the joint position and velocity tracking errors for desired joint position $q^*_d$ and velocity $\dot{q}^*_d$ are:

\begin{equation} \label{Errors}
    e(t)=q^*_d(t)-q(t), \hspace{0.5cm} \dot{e}(t)=\dot{q}^*_d(t)-\dot{q}(t).
\end{equation}
Further, $K_p, K_v \in \mathbb{R}^{n\times n}$ are fixed pre-determined symmetric, positive definite position gain and velocity gain matrices. We assume this PD controller adequately tracks trajectories.
This allows for refining the manipulator's torque $\tau(t)$ with $u(t)$$=$$(q_d^*(t),$$\dot{q}_d^*(t)),$ where $q(t), \dot{q}(t)$$ \in$$ \mathbb{R}^n$ are joint position and velocity at time $t,$ respectively. We assume the initial robot position and velocity $q_0,\dot{q}_0$ are known and that a unique solution to \eqref{Dynamics} under \eqref{PD_Control} exists $\forall t \geq 0$. The hardware-limits of the joint position $q$ and joint velocity $\dot{q}$ for \eqref{Dynamics} are $q \in [q_{\min}, q_{\max}]$ and $\dot{q} \in [\dot{q}_{\min}, \dot{q}_{\max}]$, 
where $q_{\min}, q_{\max}, \dot{q}_{\min}, \dot{q}_{\max}$$\in$$ \mathbb{R}^n$.

Using $\dot{q}$, the end effector space velocity is $v = J_t \dot{q},$ where $J_t \in \mathbb{R}^{3\times n}$ is the translational part of the Jacobian. The end effector velocity limits are $v_{\max}, v_{\min} \in \mathbb{R}^3$. Our goal is to design a reference trajectory that evolves according to single integrator dynamics $\dot{q}^*_d = u_d$. Using integration, the corresponding next desired positions is $ {q}^*_d(t)=\int^{t}_{t_0} \dot{q}_d^*(s)ds$. This results in the control $u=(q^*_d,\dot{q}^*_d)$ for \eqref{Dynamics} and \eqref{PD_Control}.

As the robot operates near a human, we consider the deviation the robot may have following its desired control. Therefore, we make the following assumption:
\begin{assumption} 
\label{boundedError}
    There exists a low-level controller $u_d=k(x,o_{hr},t)$ that informs the control law  \eqref{PD_Control} for the robot manipulator \eqref{Dynamics} operating near a human 
    such that:
    \begin{equation} \label{ErrorBounds}
        \Vert\dot{e}(t)\Vert_2 \leq M\Vert\dot{e}_0\Vert_2, \quad \forall t\geq 0
    \end{equation}
for some $M \in \mathbb{R}_{>0}$ along the solution $x(t)=(q(t),\dot{q}(t))$ of the closed-loop system \eqref{Dynamics} under $k(x,o_{hr},t)$ with $q(t_0)=q_0$, $\dot{q}(t_0)=\dot{q}_0$, $e(t_0)=e_0 \neq 0$, and $\dot{e}(t_0)=\dot{e}_0 \neq 0$. 
\end{assumption}

Within Assumption~\ref{boundedError}, we assume that the starting tracking errors are non-zero. This effectively means that $q(0) \neq q_d^*(0)$ and $\dot{q}(0) \neq \dot{q}^*_d(0)$ meaning the start is defined by the first non-zero tracking errors sent to the PD controller \eqref{PD_Control}. We assume the human acts fully autonomously. At each time $t$, the robot accurately senses and observes the human in three key locations: shoulder $p_s \in \mathbb{R}^3$, elbow $p_e \in \mathbb{R}^3$ and hand  $p_h \in \mathbb{R}^3$ making up human state $p_{ha}(t) = (p_s(t), p_e(t), p_h(t))$. This results in the robot observation space $o_{hr}=(q,\dot{q}, p_{r},v,p_{ha})$, where $p_r \in \mathbb{R}^3$ is the robot end effector position.

 \subsubsection{TRIK (Trajectory Refinement with iKinQP)} \label{TRIKHeader}

TRIK \cite{spalterECC} enforces safety for a manipulator \eqref{PD_Control} through refining a given nominal trajectory $(q_n,\dot{q}_n)$ evolving according to single integrator dynamics with state $x_r=q$, control $u_d=\dot{q}_d^*$, and observation space $o_{hr}$. Using integration, a corresponding $q_d^*$ is found and the full refined control $u^*=(q_d^*,\dot{q}_d^*)$ is used on \eqref{PD_Control}. In TRIK, safety follows the ISO/TS 15066's \cite{ISO15066} power and force limiting (PFL) safety standard.

 PFL \cite{ISO15066} necessitates a robot to limit its velocity when operating near a human to ensure the maximum energy transferred to a person during a potential contact does not result in injury. This leads to the PFL velocity limit $v_{PFL,j} = \frac{F_{max,j}}{\sqrt{\mu_j k_j}}$, with a minimum of $v_b$$=$$\min_jv_{PFL,j}$ 
over all considered regions of the human arm $j$ representing shoulder, elbow, and hand. Here, $F_{max,j}$ is the maximum contact force, $k_j$ is the stiffness constant, and $\mu_j$ is the reduced mass between the robot and human body area.

Based on this, TRIK's safety CBF-QP follows the form \eqref{CBF-QP}, where $u = \dot{q}_d$, cost function is $\mu  \Vert q_n - (q+\delta t\dot{q}_d)\Vert_2^2+ \lambda \Vert\dot{q}_d\Vert_2^2$, and hardware limits are enforced by $lb(q) \leq s(q,o_{hr})\dot{q}_{d} \leq ub(q)$. Here, the cost function has the robot motion go toward desired joint position $q_n$, given by the nominal policy, from current position $q$ over a time step of $\delta t$ and also smooths the motion with $||\dot{q}_d||$. These are weighted by $\mu   ,\lambda \in \mathbb{R}_{>0}$. Further, $lb(q) = \text{max}([\dot{q}_{\text{min}}, \frac{q_{\text{min}}-q}{\delta t}])$ and $ ub(q) =\text{min}([\dot{q}_{\text{max}}, \frac{q_{\text{max}}-q}{\delta t}]) $ account for the joint position and velocity lower and upper hardware limits respectively. The safety CBF function is: 
\begin{equation} \label{CABV_CBF}
h(q, o_{hr})=d(q,p_{ha})-(1-s(q,o_{hr}))d_{buf\!f}
\end{equation}
with corresponding safe set:
\begin{equation} \label{CABV_SafeSet}
    \mathcal{S} = \{ (q,o_{hr}): h(q,o_{hr}) \geq 0 \},
\end{equation}
where $s(q,o_{hr})$, defined in \eqref{scaling}, simultaneously adapts the safety margin $d_{buf\!f} \in \mathbb{R}_{>0}$ with $(1-s(q,o_{hr}))d_{buf\!f}$ and regulates the robot joint velocity $s(q,o_{hr})\dot{q}_d$. This is so the robot can move as fast as is safely possible given its proximity to the human. Grounded, this means as $s\rightarrow1$, $(1-s(q,o_{hr}))d_{buf\!f} \rightarrow 0$ and $s(q,o_{hr})\dot{q}_d \rightarrow \dot{q}_d$, as no intervention is needed. Further, as $s\rightarrow0$, $(1-s(q,o_{hr}))d_{buf\!f} \rightarrow d_{buff}$ and $s(q,o_{hr})\dot{q}_d \rightarrow 0$ when maximum intervention is used. 

Function $d(q, p_{ha})$  checks the distance between every robot and human joint considered, represented using convex objects providing conservative bounds. The joint space $q \in \mathbb{R}^n$ grounds each robot joint to a $p_{r,k} \in \mathbb{R}^3, k \in \{1, ..., n\}$ position. The Gilbert Johnson Keerthi (GJK) algorithm \cite{gjk} then calculates the distance between each component of the robot and human objects, $d(\mathcal{R,H})$. The value of $d(q,p_{ha})$ comes from using $d(\mathcal{R,H})$, with $p_{ha}\in \mathcal{H}$ and $p_{r,k} \in \mathcal{R}$. In \cite{ashkanazy2023collisionfree}, $d(q,p_{ha})$ is shown to be continuously differentiable. The scaling factor $s(q,o_{hr})$ is:
\begin{align} \label{scaling}
    s(q,o_{hr}) &= \min_s -s \\
    &s.t. \hspace{0.1cm} s \leq 1-\frac{d(q,p_{ha})-d_{stop}(\dot{q})}{d_{buf\!f}} \\
    &sv_{d_i} \leq v_{b}, \hspace{0.05cm} i \in\{1,2,3\} \\
&    0 \leq s \leq 1
\end{align}
where the end effector velocity is represented component-wise in $v_{d_i}, i$$\in$$\{1,2,3\}$ and must be kept below PFL bound $v_b$. The avoidance buffer is scaled based on $d_{stop}(\dot{q})$, the predicted distance to collision using adaptive brake bound $t_b(\dot{q})=\frac{max_i |\dot{q}_i|}{\ddot{q}_{i,max}}$ \cite{lacevic2022safe}. The bound is based on the robot's maximum joint acceleration $\ddot{q}_{i,max}$, control time $t_{control}$, and sensing update time $t_{sensing}$. This assumes worst-case bounds for the human velocity $v_h$.
Here, $d_{stop}(\dot{q})=v_h(\frac{max_i |\dot{q}_i|}{\ddot{q}_{i,max}} + t_{control}+t_{sensing})$. Our previous work \cite{spalterECC} established that $s(q,o_{hr})$ is continuous differentiable with respect to $q$ with  $\pdv{s(q,o_{hr})}{q}=\frac{1}{d_{buf\!f}}\pdv{d(q,p_{ha})}{q}.$ Using \eqref{CABV_CBF} we can deduce that $\dot{h}(q,\dot{q}_d, o_{hr})=2\pdv{d(q,p_{ha})}{q} \dot{q}_d.$

\section{Technical Approach}

To ground the technical discussion, we ground the R2H handover task as the robot retrieving an object and then handing it over to a human. 
We assume that an offline nominal control law $u_n=(q_n,\dot{q}_n)$ completes the task. Our technical contribution is then a control law $u=(q^*_d,\dot{q}^*_d)$ that minimally deviates from $u_n$ while adhering to safety as per Definition \eqref{SafeSetDef} and accounting for computed human trust in the robot.
To do so, we introduce a Dynamic Trust Model \eqref{TrustModel} 
and then integrate it into the TRIK safety controller to form Trust-Aware TRIK \eqref{TrustInformedFilter}.

\subsection{Dynamic Trust Model} \label{TrustModel}

We assume the robot is equipped with a trust mechanism that computes human trust updates at discrete time steps
$t_k\in \mathcal{T},$ where $\mathcal{T}=\{t_k : k \in \mathbb{N}, t_k=k \delta t \}$ and $\delta t>0$ is the sampling period. 
The discrete time $t_k$ directly relates to continuous time $t$ through $t \in \mathbb{R}_{\geq 0}= \bigcup\limits_{t_k \in \mathcal{T}} [t_k, t_{k+1})$. 
This section details the development of our novel trust mechanism that computes a human's trust in the robot at discrete time steps $t_k$. 
Motivated by \cite{walker2015robot, hale2019trust}, we model human trust in the robot at a given time step $t_k$ as:
\begin{equation} \label{Eq_Trustk1}
\begin{gathered}
    T(t_k) = \gamma T(t_{k-1})+\rho(\sigma \mathcal{G}^c(t_{k-1},t_k)+\eta \mathcal{P}(d(t_k),\psi)) 
\end{gathered}
\end{equation}
where $\mathcal{G}^c(\cdot), \mathcal{P}(\cdot) \in [-1,1]$ are the robot performance gain and the person's perceived danger, defined formally below. Perceived danger is included here since a robot perceived as dangerous by a person may be trusted less \cite{saad2025development}.
$\gamma \in \mathbb{R}_{>0}$ and $\rho \in \mathbb{R}_{>0}$ are the rate of decay of the human's trust and the human's propensity to trust \cite{colquitt2007trust}, respectively. 
$\sigma, \eta \in \mathbb{R}_{>0}$ are weights determining the importance of robot performance (performance weight) and robot perceived danger (perceived danger weight) in establishing $T(t_k).$ 

\begin{lemma} \label{TrustInvariance}
Consider the trust dynamics \eqref{Eq_Trustk1} and 
assume that $\gamma + \rho(\sigma+\eta) \leq 1$.
Then, the set $[-1,1]$ is forward invariant for \eqref{Eq_Trustk1}. 
\end{lemma}

\proof
Using \eqref{Eq_Trustk1}, triangle inequality and the fact that $\gamma, \rho, \sigma, \eta \in \mathbb{R}_{>0}$, we obtain $ |T(t_k)|\leq \gamma |T(t_{k-1})| + \rho \sigma|\mathcal{G}^c(t_k)| + \rho \eta |\mathcal{P}(t_k)|.$
By definition, $\mathcal{G}^c(\cdot), \mathcal{P}(\cdot) \in [-1,1]$ $ \implies |\mathcal{G}^c(\cdot)| \leq 1, |\mathcal{P}(\cdot)| \leq 1$ and $|T(t_{k-1})|\leq 1$, thus 
$  |T(t_k)| $ $\leq \gamma + \rho \sigma + \rho \eta $ $\leq 1,$ where the latter inequality holds by Assumption. Thus, $T(t_k)\in[-1,1],$ for every $t_k $ $\in $ $\mathcal{T}.$  \qed






\begin{assumption} \label{PerfMoreThanNorms}
The parameters $\eta,\sigma \in \mathbb{R}_{>0}$ of \eqref{Eq_Trustk1} satisfy $0<\eta<\sigma<1$ and $\sigma + \eta \leq 1$.
\end{assumption}
Assumption \ref{PerfMoreThanNorms} assigns higher weight to robot performance gains when computing trust $T(t_k)$ \eqref{Eq_Trustk1} following prior studies \cite{wang2023human} which found performance to be the most important trust factor. Further, by Assumption \ref{PerfMoreThanNorms}, it follows that $\gamma+\rho \leq 1$.

\subsubsection{Performance Gain $\mathcal{G}^c$ 
} \label{Perf}

The robot performance gain $\mathcal{G}^c$ quantifies the amount by which the robot has gotten closer to achieving the goal expected by the person. In achieving this, we assume at the start of the task the robot is given a list of ordered sub-goals that must be achieved and which automatically switch upon completion. A sub-goal is considered complete when $||p_r(t_k)-p_g(t_k,T(t_{k-1}))|| \leq r$, where $p_g \in \mathbb{R} \times \mathbb{R} \rightarrow \mathbb{R}^3$ is the current sub-goal and $r>0$ is a sufficiently small tolerance to reach $p_g$. 
For a R2H handover, this may include retrieving the object then reaching a handover point. Therefore, we formulate $\mathcal{G}^c$ and robot performance $\mathcal{G}$
based on the
robot end effector $p_r(t_k)$ distance to its current sub-goal $p_g$ in the R2H handover task. $\mathcal{G}$ is defined as:
\begin{equation} \label{RoboPerf} 
    \begin{gathered}
         \mathcal{G}(t_k, p_{r}(t_k), p_g(t_k,T(t_{k-1})))= ||p_{r}(t_k)-p_g(t_{k}, T(t_{k-1}))||
    \end{gathered}
\end{equation} 
where $\mathcal{G}:\mathbb{R}\times \mathbb{R}^3 
\times  \mathbb{R}^3 \rightarrow \mathbb{R}$. For the sake of space, we simplify the notation in future use to $\mathcal{G}(t_k)$ to show dependence on current time step $t_k$. Here, the possible sub-goals $p_g(t_k, T(t_{k-1}))$ 
are to reach pre-determined object $l$ grasp point $p_{og,l} \in \mathbb{R}^3$, reach a goal handover point $g^h(t_k, T(t_{k-1})),$ where $ g^h : \mathbb{R} \times \mathbb{R} \rightarrow \mathbb{R}^3$, and reach the placement location of the $l$-th object used in the complete task, where $l\in \mathbb{N}.$ 
The $p_{op,l}$ goal is included to allow the R2H handover to be part of a longer-term task that involves a pick-place of objects as well as a R2H handover. 
This means  $p_g(t_k,T(t_{k-1}))$$=$$\{p_{og,l}, g^h(t_k, T(t_{k-1})), p_{op,l}\}$. 


 The goal handover point $g^h(t_k,T(t_{k-1}))$ adjusts the position where the handover should take place based on the computed trust $T(t_k)$. When given an initial goal handover position $g^h(0)=g^h_e$, if the computed trust indicates the human starts to distrust the robot, $T(t_k)<0$, the goal handover point will be moved farther away from $g^h_e$. The reverse also is true, where when $T(t_k)\geq 0$, the goal handover point will move closer to $g_e^h$. This is represented by
$g^{h}(t_k,T(t_{k-1}))$ $=$ $g^{h}(t_{k-1})$$ +$ $ |T(t_{k-1})|\begin{cases}
        g^{h}(t_{k-1})-g^h_e & \text{if } T(t_{k-1}) < 0 \\
        g^h_{e}-g^{h}(t_{k-1})  & \text{if } T(t_{k-1}) \geq 0 \\
    \end{cases}$,
%
where the notation for $g^{h}(\cdot)$ for $t_{k-1}$ was simplified to $g^h(t_{k-1})$ for space. In future use we will use $g^h(t_k)$ notation. 

Based on the robot performance $\mathcal{G}$, we define the difference of the robot performance at $t_{k-1}$ and $t_k$ as $\Delta \mathcal{G}(t_k,t_{k-1}) = \mathcal{G}(t_{k-1})- \mathcal{G}(t_k)$. 
Grounded this would mean that at time $t_{k-1}$ the robot was $d_1>0$ away from the intended handover goal position, while at $t_k$ the robot is $d_2$, $d_1>d_2>0$, away. Therefore, we expect $\mathcal{G}(t_{k-1})-\mathcal{G}(t_k)=d_1-d_2 > 0$ to represent an increase in performance. To fit the 
$\Delta \mathcal{G}(t_k,t_{k-1})$ into the $[-1,1]$ range for computing trust, we clip the performance gain to:
\begin{equation} \label{clip}
\begin{gathered}
    \hspace{-5.8cm} \mathcal{G}^c(t_k,t_{k-1}) = \\
    \hspace{1cm}\begin{cases}
    -1 & \text{if } \Delta \mathcal{G}(t_k,t_{k-1})  < -1 \\ 
    \Delta \mathcal{G}(t_k,t_{k-1}) & \text{if } -1 \leq \Delta \mathcal{G}(t_k,t_{k-1}) \leq 1 \\
    1 & \text{if } \Delta \mathcal{G}(t_k,t_{k-1})  > 1
  \end{cases}
  \end{gathered}
    \end{equation}


 \subsubsection{Perceived Danger $\mathcal{P}$} 
 \label{Proxemics}

The goal of considering the robot's perceived danger is to penalize the robot when not adhering to the person's desired minimum robot stopping distance. 
This is in contrast to the robot performance which is based on minimizing distances to target locations. 

We use the preferred stopping distance developed and validated in human studies by \cite{oechsner2025influence}: $b_{prox}(\psi)=(0.144\psi+15.171)/100$ to ground our perceived danger distance buffer. This perceived danger distance buffer uses the database of perceived kitchen object dangers \cite{leusmann2023database} to ground the perceived danger index $\psi$ of the robot when holding an object on a scale from $0$ (low danger) to $100$ (high danger). The full database \cite{leusmann2023database} contains the danger indexes of $153$ kitchen objects studied over $300$ participants.
We can thus test how close the end effector is to $b_{prox}(\psi)$ with $d_{prox}(t_k,p_{r}(t_k),p_h(t_k),\psi) := d(t_k)-b_{prox}(\psi),$
where $d(t_k):=\Vert p_{r}(t_k)-p_h(t_k)\Vert.$ 
Therefore, we formulate the robot's perceived danger with a sigmoid function as it is monotonically increasing and can be scaled to fit our domain of $d(t_k) \in [0,1]$. 
This leads to:
\begin{equation} \label{NormsFunct}
    \mathcal{P}(t_k,d(t_k),\psi)=\frac{a}{1+e^{-b*d_{prox}(t_k,p_{r}(t_k),p_h(t_k),\psi)}}-c
\end{equation}
where $a,b,c \in \mathbb{R}_{\geq 0}$ are chosen to scale the sigmoid function so that as $d(t_k)\rightarrow0$, $\mathcal{P}(t_k,d(t_k),\psi) \rightarrow -1$ and ensure that at $d(t_k)=b_{prox}(\psi)$, $\mathcal{P}(t_k,b_{prox}(\psi),\psi) = 0$.

\subsection{Trust-Aware TRIK} \label{TrustInformedFilter}
 
When given nominal control $(q_n,\dot{q}_n)$, Trust-Aware \systemshorthand[] uses the most recently computed trust value $T(t_k)$ to inform the control law design; specifically to decide how conservative the robot should act when operating near the human. 
The choice of control input 
depends on 1) the objective function pushing the robot towards the nominal control $q_n$ and 2) the hard safety constraint. 
We use the current computed trust value to add conservativeness to both. 
For $q_n$, the computed trust value can push the robot away from the nominal control and towards a known safe prior joint position $q_0$ using $\Vert (q_n + (\frac{1-T(t_k)}{2})(q_0-q_n)) - (q+\delta t\dot{q}_d)\Vert_2^2 $. 

To extend the conservativeness of the safety constraint, 
we take inspiration from input-to-state safety (ISSf) \cite{kolathaya2018input} and add a term denoting the added conservativeness based on the current computed trust which we scale to the size of known safety buffer $d_{buf\!f}$. Therefore, given the current computed trust $T(t_k)$, we want to be most conservative when $T(t_k)<0$ (distrust) and least conservative as $T(t_k) \rightarrow +1$ (full trust). Thus, we introduce the following trust-aware relaxation buffer:
\begin{equation} \label{TrustRelaxation}
    \delta(T(t_k))=(1-T(t_k))d_{buf\!f}+\epsilon
\end{equation}
where $\epsilon \in \mathbb{R}_{\geq 0}, \epsilon < d_{buff}$ and $\delta: [-1,+1] \rightarrow [\epsilon, 2d_{buf\!f}+\epsilon]$. From this, we construct a trust-aware relaxed safe set for \eqref{CABV_SafeSet}:
\begin{equation} \label{TrustSafeSet}
\mathcal{S}_T = \{(q,o_{hr}): h(q,o_{hr}) \geq \delta(T(t_k)) \}.
\end{equation}

Then, a Trust-Aware controller building off TRIK for $t \in [t_k, t_{k+1}), k \in \mathbb{N}$ is found as a solution to following problem:
\begin{subequations} \label{TrustInformedTRIK}
    \begin{align} 
&\min_{\dot{q}_d \in \mathbb{R}^n} \; \mu\Vert (q_n + (\frac{1-T(t_k)}{2})(q_0-q_n)) - (q+\delta t\dot{q}_d)\Vert_2^2  \nonumber \\ 
      &  \hspace{0.9cm}+ \lambda \Vert\dot{q}_d\Vert_2^2 \\
         \label{SafetyTrustC} &\text{s.t.} \quad \dot{h}(q,o_{hr},\dot{q}_d)  \geq -\alpha(h(q,o_{hr}))+{\delta(T(t_k))},  \\
       & \qquad lb(q) \leq s(q,o_{hr})\dot{q}_{d} \leq ub(q). \label{ScaledHWConstraints}
    \end{align}
    \end{subequations} 
where $\dot{h}(q,o_{hr},\dot{q}_d) = \pdv{h}{q}\dot{q}_d+\pdv{h}{p_{ha}}\dot{p}_{ha}=2(\pdv{d(q,p_{ha})}{q}-\pdv{d(q,p_{ha})}{p_{ha}}\dot{p}_{ha})$, where $\dot{p}_{ha}=v_{ha,obs}+w_{ha}$. Since $d(q, p_{ha})$ represents the minimum distance between convex objects, we can represent it by $d(q,p_{ha})=\min\{||p_r-p_{ha}||^2_2, p_r \in \mathcal{R}\}$, where $\mathcal{R}$ represents the convex objects making up the robot arm. If we assume that the minimum distance between the robot and human is at the robot's end effector, then $\pdv{d(q,p_{ha})}{p_{ha}}=-2(p_r-p_{ha})^T$. Therefore, $\dot{h}(q,o_{hr},\dot{q}_d)=2(\pdv{d(q,p_{ha})}{q}-2(p_{ha}-p_r)^T(v_{ha,obs}-w_{ha}))$. Here, $v_{ha,obs}$ represents the observed human hand velocity and $w_{ha}=a_{ha,max}t_{control}$ represents the worst-case error in human hand velocity estimation in terms of the maximum hand acceleration $a_{ha,max}$ and time between updates to human observation $t_{control}$. Further, the $h$ function does not depend on the computed trust $T$, therefore $\dot{h}(q,o_{hr},\dot{q}_d)$ in \eqref{SafetyTrustC} is well defined. Computed trust is instead considered to be a known relaxation value that is constant in each $[t_k,t_{k+1})$. 

\begin{assumption} \label{FeasibleHuman}
The QP \eqref{TrustInformedTRIK} is feasible for every $t \in \mathbb{R}_{\geq 0}$.
\end{assumption}

The above assumption is standard, as seen in prior work including \cite{shi2023safety}. In practice, when collaborating on real-world tasks, as in the example tasks in Section~\ref{Experiments}, the robot and human are working together towards a shared goal where the human's ability to complete its task is fully dependent on the robot's help. In these cases, the human moves in such a way that Assumption~\ref{FeasibleHuman} holds. 

\begin{theorem} \label{TrustBasedSafetyThm}
Consider system \eqref{Dynamics}, safe set $\mathcal{S}_T$ defined in \eqref{TrustSafeSet}, where $h(q,o_{hr})$ is a continuously differentiable function defined in \eqref{CABV_CBF} and $T(t_k)$ computed trust at $t_k\in \mathcal{T}$ evolving according to \eqref{Eq_Trustk1}. Let Assumptions \eqref{boundedError}- 
\eqref{FeasibleHuman}
hold.  
Assume further there exists 
$C_h \geq \frac{(1-\alpha)\epsilon}{M||\dot{e}_0||_2}$ such that $\Vert\pdv{h}{q}\Vert_2 \leq C_h$ for every $(q,o_{hr}) \in \mathcal{S}_T$.
Then,
the robot system interacting with a human under control law \eqref{PD_Control}, where $\dot{q}_d^*\equiv\dot{q}^*_d(q,o_{hr})$ is the optimal solution of \eqref{TrustInformedTRIK} at $t \in [t_k, t_{k+1}), k \in \mathbb{N}$ 
and $q_d^*$ found through integration,
satisfies: 
\begin{equation}
         (q_0, o_{hr,0}) \in \mathcal{S}_0
        \implies (q(t),o_{hr}(t)) \in \mathcal{S}_T, \hspace{0.05cm}\forall t \geq t_0
    \end{equation}
where:
\begin{align} \label{S0set}
&\mathcal{S}_0 = \{(q, o_{hr}): h(q,o_{hr}) + \frac{C_hM ||\dot{e}_0||_2}{\alpha} - \frac{{\epsilon}}{\alpha} \geq 0 \},
\end{align}
is a subset of $\mathcal{S}_T$, $\mathcal{S}_0 \subseteq \mathcal{S}_T$ and
with parameter $\alpha \in (0,1]$ being the linear class $\mathcal{K}$ function of \eqref{TrustInformedTRIK}. Further, $M$ is from Assumption \eqref{boundedError} and $\epsilon$ is from \eqref{TrustRelaxation}.
 
\end{theorem}

\proof
Differentiating $h(\cdot)$ and using \eqref{Errors}, \eqref{boundedError},   and Cauchy-Schwartz inequality we obtain $\dot{h}(q, o_{hr},\dot{q}) \geq \dot{h}(q,o_{hr},\dot{q}^*_d) - ||\pdv{h}{q}||_2 ||\dot{e}||_2 $
which using  Assumption~\eqref{boundedError}, \eqref{SafetyTrustC}, and \eqref{TrustRelaxation} leads to:
\begin{align*}
\dot{h}(q,o_{hr},{\dot{q}}) 
\geq -\alpha(h(q,o_{hr}))+{{\epsilon}}-C_h M ||\dot{e}_0||_2
\end{align*}
Let $y: \mathbb{R}_{\geq t_0} \rightarrow \mathbb{R}$ be a function defined as:
\begin{align}
y(t) = (h(q_0,o_{hr,0})+\frac{C_hM||\dot{e}_0||_2}{\alpha}-\frac{{\epsilon}}{\alpha})e^{-\alpha t} \nonumber \\ - \frac{C_h M ||\dot{e}_0||_2}{\alpha} + \frac{{\epsilon}}{\alpha}
\end{align}
with $y(t_0) = h(q_0,o_{hr,0})$ that satisfies $\dot{y}(t)= -\alpha(y(t))-C_hM||\dot{e}_0||_2 + \epsilon.$ 
Note that for $(q_0,o_{hr,0}) \in \mathcal{S}_0,$ it holds that $y(t) \geq \frac{{\epsilon}-C_h M||\dot{e}_0||_2}{\alpha}\geq \epsilon \geq 0, \forall t \geq {t_0}$ since $\alpha \in (0,1], C_hM||\dot{e}_0||_2\geq(1-\alpha)\epsilon, \epsilon \in [0, d_{buff}], d_{buff}\in(0,1)$ and 
$h(q_0,o_{hr,0})+\frac{C_hM||\dot{e}_0||_2}{\alpha}-\frac{{\epsilon}}{\alpha} \geq 0.$ 
Thus by the comparison lemma we obtain $
h(q(t),o_{hr}(t))\geq \frac{{\epsilon-C_hM||\dot{e}_0||_2}}{\alpha} \geq \epsilon, \forall t \geq t_0.$

Then, for $\mathcal{S}_0 \subseteq \mathcal{S}_T$ using \eqref{S0set}, \eqref{TrustRelaxation}, and \eqref{TrustSafeSet}:
\begin{align}
    \epsilon \geq \frac{C_hM||\dot{e}_0||_2-\epsilon}{\alpha}
\end{align}
which means when $C_h \geq \frac{(1-\alpha)\epsilon}{M||\dot{e}_0||_2}$, $\mathcal{S}_0 \subseteq \mathcal{S}_T$. 
\qed

Therefore, if the initial state is such that $h(q_0,o_{ha,0}) \geq \frac{\epsilon-C_hM ||\dot{e}_0||_2}{\alpha},$
then the disturbance caused by \eqref{boundedError} and \eqref{TrustRelaxation} won't allow the robot to exit $\mathcal{S}_T$ when following \eqref{PD_Control},\eqref{TrustInformedTRIK}.

\section{Experimental Evaluation} \label{Experiments}


The proposed approach is validated across two experiments. In both experiments, we assume the person's propensity to trust is given following a prior HRI study \cite{hancock2011meta}. Future work will explore measuring this value through a pre-study questionnaire \cite{dragostinov2022preliminary} with real users. Following Assumption \ref{PerfMoreThanNorms} and assuming $\gamma$ takes its maximum value, this means that the only free parameters remaining for the computed trust are the performance weight $\sigma$ and perceived danger weight $\eta$. Once one of these parameters is set, the other follows by using Assumption \ref{PerfMoreThanNorms} and assuming the unset variable takes its maximum value.

\begin{figure}[]
    \subfigure[Simulated R2H Handover]
    {
        \centering
        \includegraphics[width=0.37\linewidth]{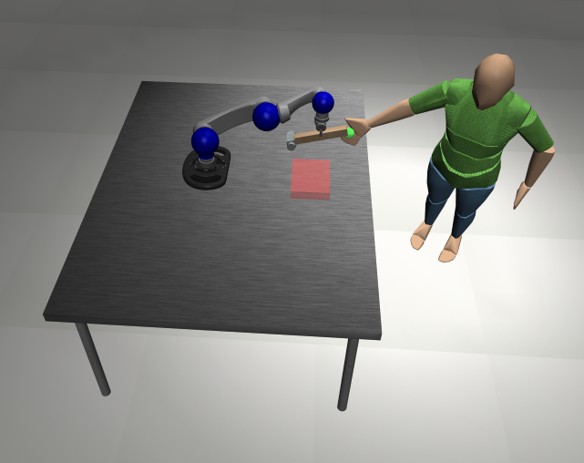}
        \label{fig:R2H_Handover}
    }
    \centering
    \subfigure[Real R2H Handover using Two Arms]
    {
        \centering
        \includegraphics[width=0.52\linewidth]{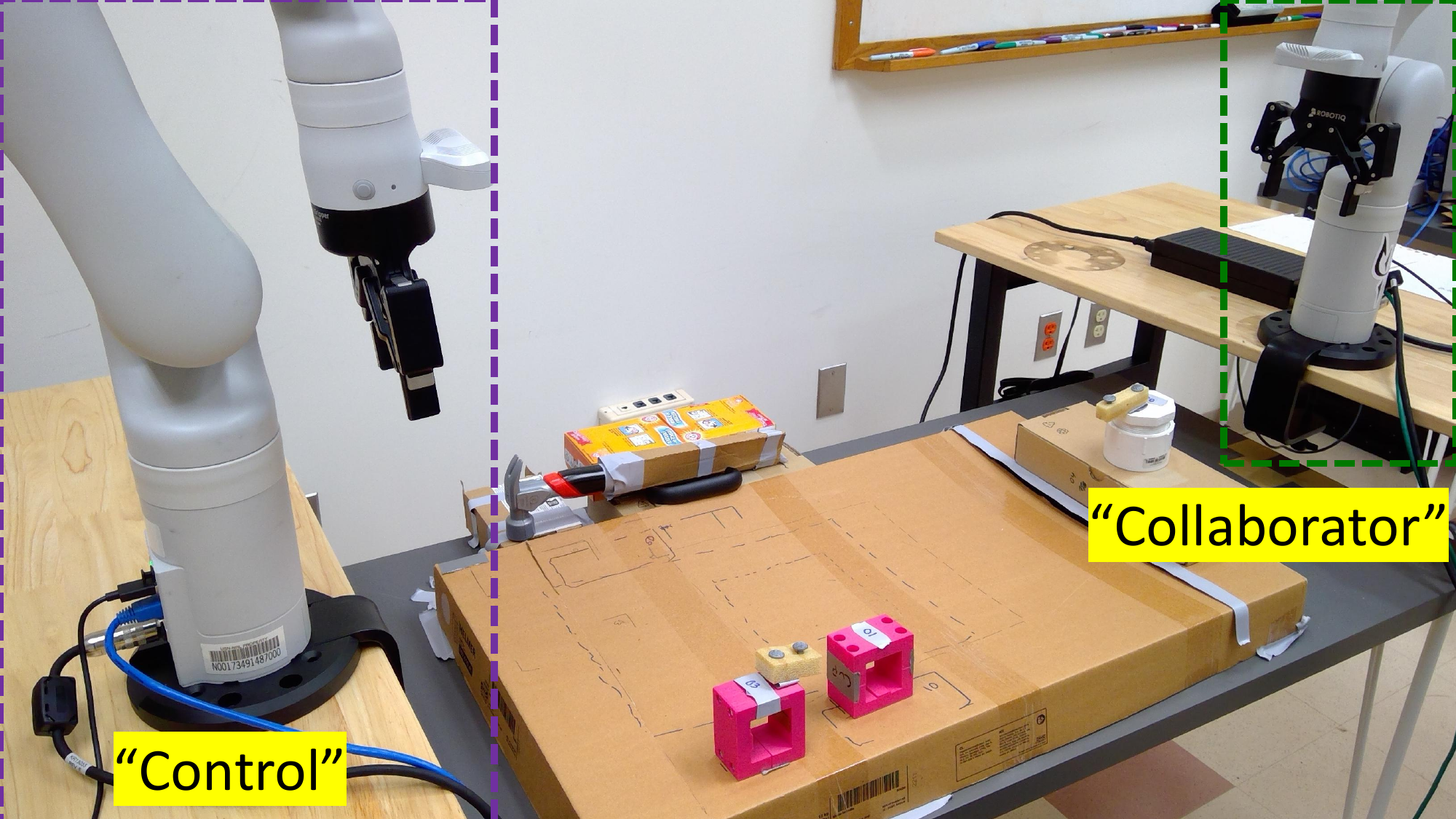}
        \label{fig:R2H_Collaborative_Assembly_Handover_Real}
    }
    \caption{Experiment conditions.
    }
    \label{fig:ReachTaskHumanTestPositions}
\end{figure}

The first experiment, \say{Trust Parameter Analysis}, evaluates the impact of varying $\sigma$ (and thus $\eta$) on the computed trust value during a simulated R2H handover task in human robot gym \cite{hrgym}. We tested three different scenarios where a person's trust would reasonably change due to the robot's actions. These were encompassed by three different pre-planned trajectories: success, unsafe, and timeout.
In the success trajectory, the robot was able to pick up and then hand the object to the human (seen in Fig.~\ref{fig:Trust_Tradeoffs}(top)), a trust building scenario. In the unsafe trajectory, the robot violated safety by colliding at a fast speed with the person's hand, which ended the episode early (seen in Fig.~\ref{fig:Trust_Tradeoffs}(middle)), a trust degradation scenario. 
In the timeout trajectory, the robot was able to successfully pick up an object, approached close to the handover position, but then never reached the handover location and moved the object slightly away from the human (seen in Fig.~\ref{fig:Trust_Tradeoffs}(bottom)), a situation where trust starts off being gained then eventually is stagnant or lost. 
The human's motion in experiment 1 used pre-recorded motions from a motion capture dataset \cite{hrgym}. The robot's motion used existing scripted policies for a Schunk 6-DOF robot arm, seen in Fig.~\ref{fig:R2H_Handover}. 
 For each trajectory, we measured the computed trust over time for the five $\sigma$ values tested. We tested a range of $\sigma$ values from high $0.975, 0.8$ to low $0.2, 0.4$ along with a mid-range $0.6017$ (from \cite{hancock2011meta}). We included both values that follow Assumption \ref{PerfMoreThanNorms} and don't, i.e. $0.2,0.4$, to show the effect of under-valuing $\sigma$. 


The second experiment, \say{Trust-Aware TRIK Validation}, validates our theoretical results with a real-world collaborative assembly task with a R2H handover using two 7-DOF Kinova Gen 3 (Kinova3) robot manipulators equipped with Robotiq 2F-85 Grippers. This experimental setup can be seen in Fig.~\ref{fig:R2H_Collaborative_Assembly_Handover_Real}. The task consists of two robots collaborating to assemble a part, with a {\em Control} arm operating autonomously and a {\em Collaborator} arm teleoperated via an XBOX controller. 
During the task, the {\em Control} arm has to place one pink part, hand the hammer to the {\em Collaborator} arm, and then place the last pink part. The \textit{Collaborator} has to place the white part and hammer in loose nails on the placed parts. 
A handover from the \textit{Control} to the \textit{Collaborator} occurs automatically once the \textit{Collaborator} fully grasps the hammer. The {\em Control} follows a pre-determined motion plan from iKinQP \cite{ashkanazy2023collisionfree}'s spline interpolation method, assuming no obstacle is in the workspace during the planning, and filters out unsafe motions using one of three safety filters: ISO/TS Speed and Separation Monitoring (SSM) \cite{ISO15066}, TRIK \cite{spalterECC}, or our Trust-Aware TRIK method. The SSM filter stops the robot before a collision with the human can occur, defined in terms of a protective separating distance (PSD) the robot must keep at all times. The \say{Trust-Aware TRIK Validation} experiment was run ten times per condition.
We measured computed trust \eqref{Eq_Trustk1}, safety \eqref{CABV_CBF}, and trust-aware relaxation buffer \eqref{TrustRelaxation} over time and the task completion time. 

\subsection{Implementation Details}

Based on Kinova3 hardware limits, we ground the following parameters: $v_{max}=0.5\frac{m}{s}$, $\dot{q}_{i,max}=0.8727 \frac{rad}{s}$, and $\ddot{q}_{i,max}=5.2 \frac{rad}{s^2}$. As the collaborator controls a tele-operated Kinova3 arm, $v_h=v_{r,max}=0.5 \frac{m}{s}$. The control frequency is $1kHz$ ($0.001s$) and the stop time needed is determined by $t_s=\frac{|\dot{q}_{i.max}|}{\ddot{q}_{i,max}}=0.16782s$.
In our ROS2 setup, we assume the time needed for the robot to react to an issued stop $t_r=0.05s$, which is equivalent to the publish rate of the Joint Trajectory Controller $t_{control}=t_r=0.05s$. 
Further, as our setup assumes the user is always fully observable when in the robot's workspace $C=0$. Following Kinova3's ROS2 Kortex guides, both robots' position uncertainty when observed through a ROS2 topic is $Z_d=Z_r=0.004m$. The SSM PSD distance threshold is defined by $PSD=(t_s+t_r)v_h+t_rv_{max}+\frac{t_S v_{max}}{2}+C+Z_d+Z_r$ \cite{ISO15066}, meaning, given the above parameters, the $PSD=0.183865$m. We assume the sufficiently small tolerance $r$ to reach sub-goal $p_g$ (Section~\ref{Perf}) is $r=0.05$.

TRIK and Trust-Aware TRIK use the julia-based MOSEK solver in JuMP as their optimization solver. 
The \textit{Control} robot uses the ROS2 joint trajectory controller in joint space and the robotiq gripper controller to send $[0,1]$ commands to the gripper. The safety filters operate at $20 Hz$. The joint trajectory controller and robotiq gripper controller run at $1 kHz$. 
We set $d_{buff}=0.05$m in our experiments. Further, from Section~\ref{TRIKHeader}, $d_{stop}(\dot{q})=0.096154\text{max}_i|\dot{q}_i|+0.0255$m,
where $t_{sensing}$$=$$0.001$ sec is the publish rate of the collaborator robot to the control robot.
We use $v_{\text{PFL}}=0.174 \frac{m}{s}$ from \cite{spalterECC} and assume a maximum acceleration $a_{ha,max}=0.5 \frac{m}{s^2}$, leading to a worst-case error in human velocity $w_{ha}$$=$$(0.025, 0.025, 0.025) \frac{m}{s}$.

In the trust model, we set perceived danger parameters $a=2, b=10, c=1$ to keep $\mathcal{P}\in [-1,+1]$ \eqref{NormsFunct} for $\psi=54.867$ ($b_{prox}(\psi)=0.2307$). Further, we set $\epsilon=0$ meaning $C_h \geq 0$ and at full computed trust $\delta(T(t_k))$ is zero. 
Following \cite{hancock2011meta}, we assume propensity to trust is $\rho=0.5982$ and then following Assumption~\ref{PerfMoreThanNorms} to set $\gamma$ to its maximum $\gamma=0.4018$.

\subsection{Results} \label{ParamTradeoffs}

\subsubsection{Trust Parameter Analysis} \label{PerfWeightTradeoffs}

\begin{figure}
    \centering
    \includegraphics[width=\linewidth]{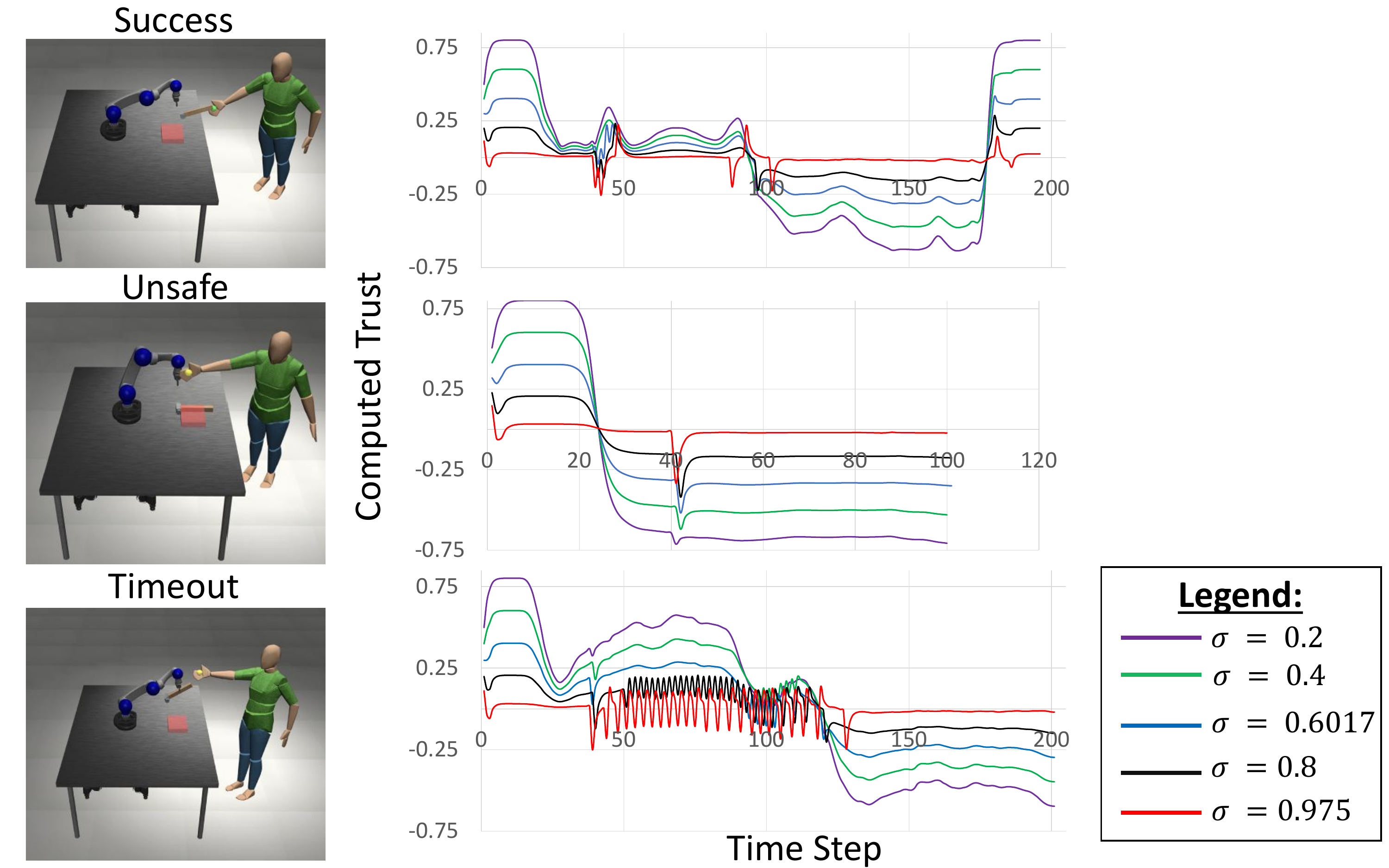}
    \caption{Trust Parameter Analysis for Success, Unsafe, and Timeout in R2H handover task over different performance weight ($\sigma$) variations.}
    \label{fig:Trust_Tradeoffs}
\end{figure}

Fig.~\ref{fig:Trust_Tradeoffs} shows how computed trust changes over time based on different performance weight $\sigma$, and therefore perceived danger weight $\eta$, values for three pre-planned trajectories: success, unsafe, and timeout. 
Our analysis of the resulting computed trust plots follows from insight from prior studies that robot performance should be the most important factor of trust \cite{wang2023human} and that unsafe robots are not trusted or used \cite{hancock2011meta}. Therefore, we assume these plots should fluctuate in trust mainly due to performance gains and losses, while penalizing unsafe scenarios. Future study will connect this to actual human trust in similar scenarios.

In the timeout condition, as $\sigma$ increased (higher weight on performance), the computed trust became less smooth and oscillated more during cases where the robot is never able to complete its task, between time steps $\sim 40$-$125$. The oscillation occurred while the robot was approaching the handover spot, and the post-oscillation part of the plot was when the robot never reached the goal handover spot and started to move the object away from the human.
This oscillatory behavior is unrealistic in representing trust by suggesting it should constantly fluctuate between trust and distrust even if the robot isn't making progress in its task. Further, the post-oscillation part of the plot should trigger a dip in computed trust due to the robot no longer making progress towards its goal. 
In the unsafe condition, high $\sigma$ values overemphasize performance, where even though the episode ends in collision, the computed trust converges to low values rather than to distrust ($<0$) as lower $\sigma$ values do. 
In the success condition, high $\sigma$ values led to gains in computed trust to not be maintained. 
Therefore, if an event occurred that caused a high performance gain, like the object being handed to the human, then a spike in computed trust occurs, as in time step $\sim 50$ and $\sim 90$. 
Further, throughout most of the successful trajectory episode when $\sigma$ is high (red), computed trust stayed at $0$ indicating the human neither trusts nor distrusts the robot. 

When $\sigma$ values are low, the emphasis on perceived danger $\mathcal{P}$ gets higher leading to higher peaks and lower dips in the computed trust values during the episode. This is due to the fact that $\mathcal{P}$ is independent of performance, instead $\mathcal{P}$ rewards or penalizes only based on the distance the robot keeps from the person in relation to the $b_{prox}(\psi)$ threshold.
Therefore lower $\sigma$ values can overemphasize this effect. Despite this, in the unsafe trajectory, 
the computed trust goes very low for lower $\sigma$ values during the collision state which is good. When looking instead at the success case, a low $\sigma$ can overemphasize the impact of the robot and human being close during the handover phase of the task (time step $\sim 100-175$) where close proximity is a necessity. 
We therefore ground the performance weight in $\sigma = 0.6017$ in the next study as it balances the effects of over- and under- weighing $\sigma$. 

\subsubsection{Trust-Aware TRIK Validation} \label{TrustAwareTRIKValidation}


\begin{table}[]
    \centering
    \begin{tabular}{>{\centering\arraybackslash}p{1.4cm}|>{\centering\arraybackslash}p{1.4cm}|>{\centering\arraybackslash}p{1.2cm}|>{\centering\arraybackslash}p{1.2cm}|>{\centering\arraybackslash}p{1.25cm}}
         Method & Avg Time & Avg $T$ & Max $T$ & Avg Safety \\ \hline
        SSM & $1$min $48.1$s & $0.351$ & $0.396$ & $0.276$  \\ \hline
        TRIK & $1$min $15.8$s & $0.328$ & $0.452$ & $0.217$  \\ \hline
        Trust-Aware TRIK & $1$min $31.2$s & $0.354$ & $0.543$ & $0.226$  \\ \hline
    \end{tabular}
    \caption{Results for SSM, TRIK, and Trust-Aware TRIK during collaborative assembly with R2H handover.}
    \label{tab:AveragesExp2}
\end{table}
Table~\ref{tab:AveragesExp2} shows the average time, average computed trust, maximum computed trust, and average safety for SSM, TRIK, and Trust-Aware TRIK in the 10 trials of the collaborative assembly with R2H handover task (Fig.~\ref{fig:R2H_Collaborative_Assembly_Handover_Real}). SSM took the longest overall, while TRIK was the quickest and Trust-Aware TRIK was in between the two. This follows from how each filter operates. While SSM stops the \textit{Control} robot until the \textit{Collaborator} moves away, TRIK and Trust-Aware TRIK create adjustable barriers based on how fast the \textit{Control} robot is moving and the robot's braking distance. Further, since Trust-Aware TRIK extends the safety bound of TRIK, Trust-Aware TRIK took longer on average than TRIK. 

\begin{figure}[]
    \centering
    \includegraphics[width=0.915\linewidth]{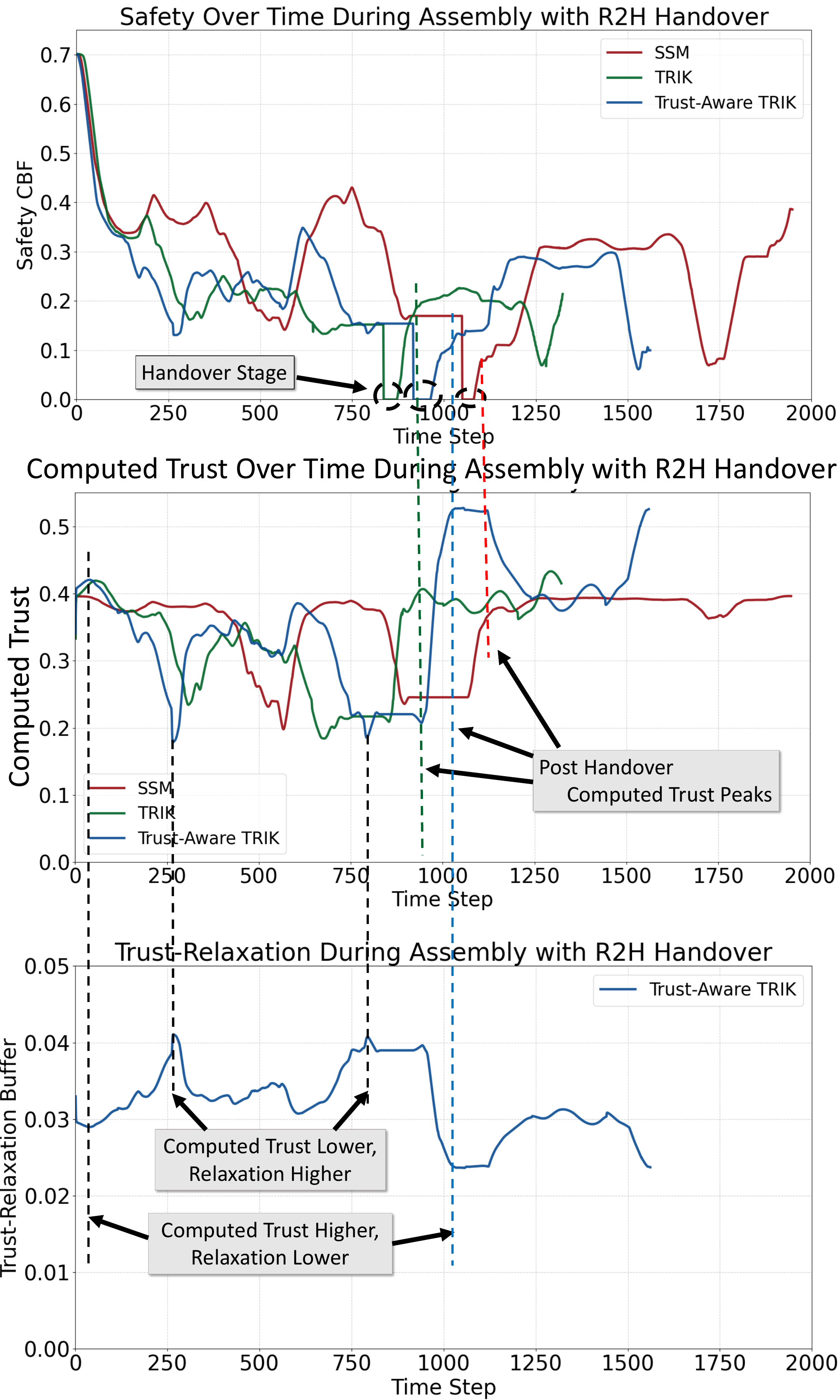}
    \caption{Safety (top), Measured Trust (middle), and Trust Relaxation (bottom) for SSM (red), TRIK (green) and Trust-Aware TRIK (blue).}
    \label{fig:TrustedTRIKPlots}
\end{figure}

On average, Trust-Aware TRIK had the highest average computed trust and maximum computed trust. While SSM came close to Trust-Aware TRIK's average computed trust value, when looking closer at an example run, as in Fig.~\ref{fig:TrustedTRIKPlots} (middle), the computed trust of SSM (red) stays close to the computed trust at the start of the episode the whole time. Therefore, while SSM is able to maintain trust, it is not able to make large gains in it.  
This can be seen when comparing the maximum computed trust values between SSM, TRIK, and Trust-Aware TRIK. 
This is despite SSM and TRIK not considering trust in their designs and Trust-Aware TRIK not directly maximizing for computed trust.

SSM had the highest average safety; this is because it prioritizes keeping large distances between the \textit{Control} and \textit{Collaborator}. Trust-Aware TRIK kept a slightly higher distance away than TRIK on average, which follows from Trust-Aware TRIK's added conservatism compared to TRIK. All were able to maintain safety by keeping a distance greater than $d_{buff}=0.05$ during the entire episode. 

Fig.~\ref{fig:TrustedTRIKPlots} shows the effect of Trust-Aware TRIK (blue) in refining a robot's motion compared to SSM (red) and TRIK (green). 
As computed trust lowered (middle), the trust-relaxation buffer (bottom) increased. 
The reverse held true as well.
The safety (top) plot highlights what Table~\ref{tab:AveragesExp2} showed, that SSM (red) had the highest overall safety while Trust-Aware TRIK (blue) is generally slightly safer than TRIK (green). The computed trust (middle) plot highlights that Trust-Aware TRIK (blue) has the highest maximum computed trust in the episode, while SSM (red) has the lowest and TRIK (green) has a lower average than Trust-Aware TRIK (blue). 


\section{Summary}

We developed a novel, dynamic model of trust for R2H handovers, and used it to construct a trust-aware safe controller. The Trust-Aware TRIK controller uses CBF-based set invariance to provide ISO/TS 15066 \cite{ISO15066} safety guarantees, and then used our trust model to inform how conservatively to adhere to the safety limits. We analyzed the impact of performance weight on computed trust in a simulated R2H handover and showed that a lower weight better matches established principles of trust. We then validated our theoretical result in a real-world collaborative assembly task with a R2H handover and showed how safety conservatism can be increased in reaction to low computed trust values in exchange for slightly longer execution times. Future work will focus on validating our novel trust model and Trust-Aware TRIK with real users to test how they map to ground-truth human trust. 

\bibliographystyle{IEEEtran}
\bibliography{Ref}

\addtolength{\textheight}{-12cm}   

\end{document}